\documentclass[11pt]{article}
\usepackage[margin=1in]{geometry}
\usepackage[T1]{fontenc}
\usepackage[utf8]{inputenc}
\usepackage{lmodern,amsmath,amssymb,booktabs,tabularx,array}
\usepackage{graphicx}
\usepackage{xurl}
\usepackage[hidelinks]{hyperref}
\usepackage{cite}
\usepackage{caption}
\usepackage{microtype}
\title{
  A Multi-Signal Dataset for Evaluating Real-World Photographs:
  Human Preferences, Automatic Metrics, and Platform Interactions
}

\author{
  Liyun Wang$^{1}$ \quad
  Bo Jiang$^{1,*}$ \quad
  Lijun Mei$^{2,*}$ \\[0.8em]
  $^{1}$School of Computer Science, Beihang University, Beijing, China \\
  $^{2}$China Mobile Jiutian AI Technology (Beijing) Co., Ltd.,
  Beijing, China \\[0.8em]
  $^{*}$Corresponding authors:
  gongbell@gmail.com, meilijun@chinamobile.com
}

\date{}

\begin{document}
\maketitle

\begin{abstract}
Image evaluation draws on multiple signals that capture different aspects of visual content. This paper presents a dataset construction study linking human judgments, automatic metrics, and platform interactions for real photographs from the Unsplash Full Dataset. Starting from a randomly sampled pool of 4,573 images, we develop 19 content categories through image- and description-assisted discovery, model-assisted aggregation, and manual review. Category-based sampling yields an annotation pool of 1,096 images. Three annotators independently evaluate 9,240 category-specific image pairs along clarity, aesthetics, and image--text matching, recording ties and confidence. Majority aggregation, targeted fourth-person adjudication, and validity checks yield 20,898 accepted pair--dimension records for regularized Bradley--Terry scoring. A complete-case subset contains 1,029 images with human scores, ten automatic metrics, and platform views and downloads. Correlation analysis characterizes relationships among the three signal families and shows that the automatic metrics differ in their associations with the human dimensions. The dataset supports the study of agreements and differences among human judgments, automatic assessment, and observed platform behavior.
\end{abstract}
\section{Introduction}

An image may be technically clear without being aesthetically appealing. A photograph may be attractive while matching its accompanying description poorly, and a frequently downloaded image may be useful for reasons unrelated to either clarity or aesthetics. These distinctions matter when automatic scores are used to select images, assess visual models, or approximate human preferences. A single aggregate quality score can conceal the fact that different evaluation signals answer different questions.

Existing research provides resources for photographic aesthetics, perceptual quality, and preferences over generated images \cite{murray2012ava,kong2016aadb,chahine2023piq23,kirstain2023pickapic,ma2025hpsv3}. These resources support important evaluation tasks, but do not by themselves establish how controlled human comparisons relate to platform behavior and multiple automatic metrics on the same real photographs. Platform statistics offer an additional observational perspective, although exposure, author visibility, and user intent complicate their interpretation. Studying all three signal families within one image collection makes these distinctions directly examinable.

This report describes a real photograph dataset with three separately recorded human dimensions: clarity, aesthetics, and image--text matching. This paper also attaches platform views and downloads and computes established automatic metrics. Content categories organize pair construction, while images retain multiple category memberships. Comparisons from these memberships are pooled by image identity to estimate one score per image and dimension.

The central contribution of this paper is an auditable image-level resource linking controlled human preference, model-based automatic assessment, and observed platform behavior. Specifically, this paper contributes: (i) a real-photograph resource linking multidimensional pairwise judgments with automatic metrics and platform interactions at image level; (ii) a category-discovery and multi-label organization procedure intended to improve within-pair comparability without forcing mutually exclusive scene labels; (iii) an independent multi-rater protocol with confidence, explicit tie handling, image-level category validity, and targeted adjudication; and (iv) a regularized global scoring procedure that pools category-local comparisons through shared image identities while preserving provenance. This combination makes it possible to ask not only which image is preferred, but also whether a metric agrees with a particular perceptual construct and whether either signal predicts observed platform use. The manuscript reports the completed construction and the accompanying reliability, sensitivity, and predictive analyses.

\subsection{Research positioning and design principles}

The dataset is designed around three principles. First, the unit of analysis is an image with multiple linked views, rather than a single scalar quality label. This avoids treating clarity, aesthetics, semantic alignment, and popularity as interchangeable. Second, the comparison context is controlled locally by categories, but the resulting scores are estimated globally through image identity. This separates the practical need for comparable pair construction from the scientific goal of cross-category analysis. Third, every transformation from source metadata to a released score is recorded as a status-bearing operation: category membership, annotation completion, confidence, adjudication, invalidity, missingness, and model inference are not collapsed into an opaque final number.

These principles distinguish the resource from a conventional aesthetic-rating dataset and from a popularity-only collection. The dataset is not intended to rank photographers or to infer a universal notion of beauty. Instead, it provides a test bed for studying when different evaluation signals agree, when they conflict, and which assumptions are required to combine them responsibly.

\section{Related Work}

\subsection{Aesthetics and perceptual quality datasets for real photographs}

AVA provides large-scale aesthetic ratings and photographic metadata, while AADB associates photographs with aesthetic ratings and attributes \cite{murray2012ava,kong2016aadb}. PIQ23 concentrates on portrait image quality and uses carefully structured comparisons \cite{chahine2023piq23}. These datasets establish real photography as an important setting for learning and evaluating aesthetic judgment and perceptual quality. The collection introduced in this paper likewise studies real photographs, but spans multiple content categories and links three human dimensions---clarity, aesthetics, and image--text matching---with automatic measures and platform behavior on the same images. It is therefore complementary to these established resources.

\subsection{Human preference annotation and pairwise ranking}

The structured comparisons in PIQ23 illustrate how pairwise judgments can reduce the difficulty of direct absolute scoring \cite{chahine2023piq23}. Pick-a-Pic and its PickScore model use pairwise feedback to study preferences over text-conditioned generated images \cite{kirstain2023pickapic}. MHP/MPS further decomposes preferences for generated images into multiple dimensions \cite{zhang2024mhp}, while HPSv3 broadens preference modeling across generated and real images \cite{ma2025hpsv3}. These works primarily evaluate generative models, but their pairwise annotation and preference-modeling strategies provide methodological references for the design adopted in this paper. The dataset contains no generated images: it compares real photographs and annotates clarity, aesthetics, and image--text matching separately. Image--text matching concerns a photograph and its original Unsplash description rather than a generation prompt. Valid pairwise records are aggregated into image-level scores with a Bradley--Terry model \cite{bradley1952paired}.

\subsection{Automatic image assessment and image--text matching metrics}

Existing automatic measures pursue different objectives. For image quality, NIQE measures departures from natural-scene statistics, MUSIQ models multiscale quality, CLIP-IQA uses vision--language representations for perceptual assessment, and ReLIQS combines original-resolution multiscale evidence with quality-aware saliency \cite{mittal2013niqe,ke2021musiq,wang2023clipiqa,gedik2026reliqs}. For aesthetics, NIMA predicts rating distributions, the LAION Aesthetic Predictor regresses aesthetic scores from visual features, Q-Align supports visual scoring through discrete text-defined levels, and FGAesQ learns fine-grained aesthetic differences from relative-ranking supervision \cite{talebi2018nima,laionaesthetic,wu2024qalign,yang2026fgaesq}. For image--text matching, CLIPScore evaluates compatibility with a pretrained vision--language model, whereas PAC-S learns a positive-augmented contrastive space for image and caption evaluation \cite{hessel2021clipscore,sarto2023pacs}. These outputs should not be treated as interchangeable components of a single quality score. This paper retains each measure separately and evaluates its relationship with the corresponding human dimension and other signals.

\section{Dataset Construction}

\subsection{Source and scope}

The source is the Unsplash Full Dataset \cite{unsplashdataset}, accessed following approval from the Unsplash Dataset team for non-commercial academic research. The source dataset was downloaded on 27 December 2025. The study begins with a random sample of 4,573 images. All subsequent sampling and evaluation concern this source pool.

\begin{figure}[!t]
\centering\includegraphics[width=\linewidth]{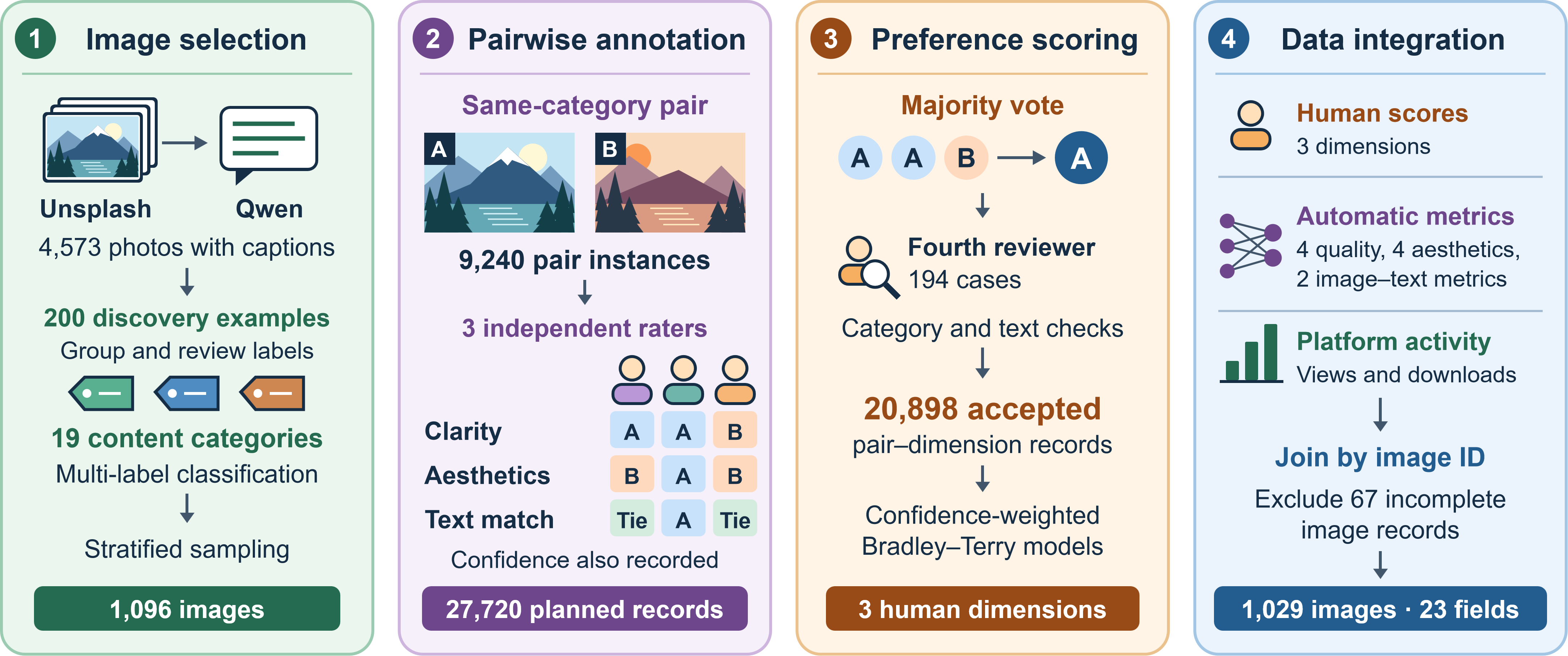}
\caption{Overview of the dataset construction pipeline. The pipeline consists of four stages: image selection, pairwise annotation, preference scoring, and data integration. Qwen-generated descriptions support content categorization, while original Unsplash descriptions are used for image--text matching. The resulting dataset contains 1,029 photographs with human preference scores, automatic metrics, and platform interaction statistics.}
\label{fig:workflow}
\end{figure}

Figure~\ref{fig:workflow} summarizes the workflow. The workflow begins with a source pool of 4,573 images and organizes it into 19 multi-label content categories. Category based sampling then produces a 1,096-image annotation pool, from which 9,240 within-category pair instances are constructed. Three dimensions are assessed for each pair, giving 27,720 planned pair--dimension records; aggregation, adjudication, and validity checks retain 20,898 records for score estimation. Finally, human scores, automatic metrics, and platform metadata are joined at image level, and 67 images with a missing retained field are excluded to form the 1,029-image complete case subset summarized in Table~\ref{tab:report1}.

\begin{table}[htbp]
\centering
\small
\setlength{\tabcolsep}{4pt}
\renewcommand{\arraystretch}{1.15}
\caption{Dataset construction stages and corresponding scale. The 20,898 accepted records refer to the 1,096-image processing pool, before complete case filtering.}
\label{tab:report1}
\begin{tabularx}{\linewidth}{@{}>{\hsize=0.95\hsize\raggedright\arraybackslash}X>{\hsize=0.30\hsize\raggedleft\arraybackslash}X>{\hsize=1.75\hsize\raggedright\arraybackslash}X@{}}
\toprule
Stage or unit & Count & Meaning \\ \midrule
Source image pool & 4,573 & Images used for content category construction and classification \\
Discovered category vocabulary & 19 & Content categories with multiple memberships allowed \\
Annotation image pool & 1,096 & Distinct images represented in the first annotation batch \\
Category specific pair instances & 9,240 & Pair entries assigned to each annotator \\
Planned pair--dimension records & 27,720 & 9,240 pair instances multiplied by three dimensions \\
Accepted pair--dimension records & 20,898 & Records entering scoring after adjudication and validity checks \\
Complete case image subset & 1,029 & Images with no missing retained analysis fields \\
\bottomrule
\end{tabularx}
\end{table}

The counts in Table~\ref{tab:report1} refer to different stages and units. Source, annotation, and complete case counts are numbers of distinct images. Pair instances are comparisons constructed within a category, whereas pair--dimension records are the three dimension-specific judgments associated with those comparisons. Because category membership is multi-label, the same unordered image pair may occur in more than one category context; such occurrences remain separate pair instances but are connected by shared image identities during global score estimation.

\subsection{Category discovery and consolidation}

This paper first uses Qwen (qwen3.8-27b) to generate a language description for every image in the source pool. This paper then draws a simple random sample of 200 images for category discovery. For each discovery image, Qwen receives the original image and its previously generated description and produces a short noun naming the content or scene. Instructions distinguish content from photographic technique: labels such as silhouette photography or film texture are not treated as content categories.

The temporary category nouns are first aggregated with model assistance and then reviewed by the author to finalize 19 content categories. Semantically similar names are merged, inconsistent granularity is reviewed, and unsuitable photographic-technique labels are removed. This discovery stage constructs a fixed vocabulary rather than providing the final labels for the entire pool.

\subsection{Full pool classification and annotation sampling}

All images are classified using a constrained choice prompt. Each input contains the image, its historical Qwen description, and the fixed category options. The model returns one or more category names, one per line, rather than numeric identifiers. Multiple labels are allowed because a photograph may simultaneously depict, for example, architecture, natural scenery, and commercial space. Classification failures are held outside the pairing procedure.

The annotation pool is selected by category based sampling with minimum coverage constraints for small categories. Category membership counts and distinct image counts are kept separate: one selected image can contribute to several category quotas. The final annotation pool contains 1,096 distinct images after batch consolidation.

\subsection{Category based pair construction}

Pairs are constructed within categories to increase content comparability. For every image--category membership, the pairing procedure targets eight distinct opponents in that category while excluding self-pairs and repeated unordered pairs within the same category. Image placement in the A/B display is randomized, and pair identifiers, image identities, and category context are retained for alignment across annotators and later auditing. This procedure produces 9,240 category specific pair instances.

Because an image may belong to several categories, it may participate in more than eight comparisons overall. The 9,240 count therefore cannot be derived by multiplying the number of distinct images by eight and dividing by two: pairing is assigned at the category-membership level. During global score estimation, comparisons across categories are connected through shared image identities; category scores are not independently normalized and then averaged.

\subsection{Human annotation protocol}

The three annotators were recruited through an external platform and had no prior relationship with the authors. Before annotation, they received training through written instructions, examples, and a quality test. They independently assess the same category specific pair list. The interface displays two images and their associated descriptions, with Chinese translations available to support reading. The three judgment dimensions are defined separately. Clarity concerns visible detail and perceptual cleanness. Aesthetics concerns overall visual appeal, including composition, color, and visual organization. Image--text matching concerns how well each image corresponds to its own accompanying description. In this last task, the two images have different descriptions; the judgment compares two image--description relationships rather than image relevance to a shared prompt.

For every dimension, the annotator selects A, B, or no clear difference. Confidence is recorded on a four-level scale, with level 1 denoting the strongest confidence and level 4 the weakest. Category mismatch is recorded through a separate validity action that skips ordinary preference annotation for the pair. Preference ties, uncompleted records, and category-invalid records are distinct states and are not pooled into a single outcome.

The Qwen descriptions used during category construction and the Unsplash descriptions used during preference annotation play different roles. Qwen-generated text is used only for category discovery and full-pool multi-label classification. Human image--text matching judgments, and the corresponding CLIP-based automatic metrics, use the original Unsplash \texttt{photo\_description} field displayed with each image. This paper preserves that original description and its validity status so that future users can model caption quality instead of silently replacing the text.

\subsection{Aggregation and targeted adjudication}

The initial aggregation uses per-dimension majority decisions among completed three-rater records. Unanimous and two-to-one outcomes are adopted when confidence entries are valid. Three-way A/B/tie disagreements and incomplete or invalid records are excluded from automatic adoption. In particular, the initial implementation does not automatically retain every pair for which only two annotators have completed matching votes.

A fourth person reviews a targeted list of 194 cases, focusing on category-validity conflicts and selected dimensions requiring review. The review is not an exhaustive adjudication of every disagreement. Category validity is assessed for each image; a pair is eligible for restored or newly adjudicated preferences when both images are valid in the relevant category. Invalid category decisions exclude that category specific pair across dimensions. Validity decisions do not imply that an image is invalid in every other category.

The review produces 130 directly adjudicated pair--dimension decisions and restores 52 existing two-rater consensus decisions. Eighty-six reviewed pair instances are excluded for category invalidity, affecting 258 pair--dimension records. The net number of adopted records increases from 20,716 before adjudication to 20,898 after adjudication. This increase describes coverage, not an independently measured improvement in label accuracy.

Separately, four descriptions are judged unusable because they contain almost no meaningful text. The corresponding image--text scores are withheld and marked description\_invalid. Eighty-eight pair--dimension records involving these images are excluded from image--text fitting. The clarity and aesthetic judgments of these images remain eligible for their respective models.

\subsection{Complete case subset}

This paper integrates human scores, platform statistics, and automatic metrics by image identity. The original processing table retains all 1,096 images and explicit scoring status. A complete case analysis subset removes three redundant reliability fields and excludes 67 images with at least one missing retained field, leaving 1,029 images. Ten automatic measures are integrated into the current complete case table, which contains 23 fields.

\section{Scoring and Signal Definitions}

\subsection{Confidence weighted preferences}

For dimension $d$, an accepted comparison between images $i$ and $j$ is encoded as $y_{ij,d}=1$ for an $i$ preference, 0 for a $j$ preference, and 1/2 for a tie. Confidence levels 1, 2, 3, and 4 map to weights 1.00, 0.75, 0.50, and 0.25, respectively. For a consensus decision, the comparison weight is the mean mapped confidence of the agreeing annotators. For a direct fourth-person decision, the fourth person's mapped confidence determines the weight. These weights are modeling choices, not calibrated probabilities that an annotation is correct.

\subsection{Regularized Bradley--Terry estimation}

This paper fits one Bradley--Terry model per dimension \cite{bradley1952paired}. With positive image ability $a_{i,d}=\exp(\theta_{i,d})$, the modeled probability that i is preferred to j is

\[
P(i\succ j\mid d)=\frac{a_{i,d}}{a_{i,d}+a_{j,d}}=\sigma(\theta_{i,d}-\theta_{j,d}).
\]

For accepted records $E_d$, write $p_{ij,d}=P(i\succ j\mid d)$. Weighted estimation maximizes

\begin{align*}
\mathcal{L}_d={}&\sum_{(i,j)\in E_d}w_{ij,d}\left[y_{ij,d}\log p_{ij,d}+(1-y_{ij,d})\log(1-p_{ij,d})\right]\\
&+\frac{\lambda}{2}\sum_i\left[\log\sigma(\theta_{i,d})+\log(1-\sigma(\theta_{i,d}))\right].
\end{align*}

The second term is equivalent to one weighted pseudo-comparison tie against a fixed reference with ability 1. The existing scoring pipeline uses $\lambda=1$. This reference is a statistical regularizer, not an additional photograph or a human annotation. It discourages extreme abilities in sparse or one-directional comparisons. Ties contribute half a weighted win to each image; a separate tie-generating model is not fitted.

The implementation uses iterative updates with at most 10,000 iterations and an absolute ability-change tolerance of $10^{-10}$. Images without any accepted comparison in a dimension are not assigned a score solely from the regularizer. All categories contribute to the same dimension-specific model through shared image identities. Repeated appearances in different categories contribute their recorded weights; this version does not claim that these observations are statistically independent.

\subsection{Score interpretation}

This paper retains $\theta_{i,d}$ as the log ability and presents an interpretable transformed score

\[s_{i,d}=100\sigma(\theta_{i,d}).\]

The score expresses the modeled preference probability against the fixed reference on a 0--100 scale. It is neither an absolute human rating nor a percentage of actual pairwise wins. A score of 50 corresponds to equality with the model reference; it does not identify a real average-looking reference image. Differences between dimensions should not be interpreted as differences on a common psychophysical scale.

The current scoring outputs also retain the number of distinct opponents, weighted wins, component identifiers, and score status. Each dimension's accepted comparison graph has one connected component in the 1,096-image processing pool. Connectivity permits linking observations across the graph, but does not establish that cross-category rankings are insensitive to sparse bridges or regularization.

\subsection{Automatic metrics}

This paper evaluates ten automatic metrics in the following order: image quality, aesthetics, and image--text matching.

Image quality is assessed by CLIP-IQA+, NIQE, MUSIQ, and ReLIQS \cite{wang2023clipiqa,mittal2013niqe,ke2021musiq,gedik2026reliqs}. NIQE measures departures from natural-image statistics and is lower-is-better. MUSIQ uses its KonIQ-trained quality checkpoint, and ReLIQS uses its KonIQ configuration. This group addresses perceptual quality broadly and is not identical to the narrower human clarity task.

Aesthetics is assessed by LAION Aesthetic, NIMA Aesthetic, Q-Align Aesthetic, and FGAesQ \cite{laionaesthetic,talebi2018nima,wu2024qalign,yang2026fgaesq}. LAION uses CLIP ViT-L/14 features and an aesthetic regression head; NIMA uses its VGG16 AVA configuration; Q-Align is run in aesthetic mode; FGAesQ provides fine-grained aesthetic scores. All outputs are retained separately.

Image--text matching is assessed by CLIP image--text similarity and standard reference-free PAC-S \cite{hessel2021clipscore,sarto2023pacs}. To keep the text input consistent across the two metrics, both receive the original Unsplash description directly. CLIP similarity uses OpenAI CLIP ViT-B/32 and stores 100 times the cosine similarity between L2-normalized image and text features. PAC-S uses its CLIP ViT-B/32 checkpoint with w=2.0. Long descriptions are truncated to the supported CLIP context length.

Preprocessing follows the recorded model configuration. CLIP similarity, CLIP-IQA+, NIQE, MUSIQ, LAION Aesthetic, NIMA Aesthetic, and Q-Align Aesthetic use RGB input with the longest side limited to 2,048 pixels before model-specific processing. CLIP similarity uses OpenAI CLIP preprocessing, with overlength descriptions safely truncated to the supported context length. FGAesQ uses its patch-based inference with deterministic filename-derived sampling seeds. ReLIQS uses the original-resolution image and official multiscale sampler. PAC-S uses its official CLIP preprocessing. These model-specific protocols are retained when comparing outputs.

The stored columns retain rounded outputs from each recorded implementation: the \texttt{clipscore} field stores CLIP image--text similarity as normalized-feature cosine similarity multiplied by 100, and standard PAC-S includes its prescribed factor of 2.0. No additional common-scale mapping is applied. NIQE is not negated in the table. Direction reversal for NIQE and fold-specific standardization are used only inside downstream predictive analyses and do not overwrite released values.

\begin{table}[t]
\centering
\small
\caption{Automatic metric storage and preference direction. The metrics are not mapped to a shared 0--100 scale.}
\label{tab:metric-scales}
\begin{tabularx}{\linewidth}{@{}lXl@{}}
\toprule
Field & Stored value & Direction \\
\midrule
\texttt{clipiqa\_plus} & Model output, three decimals & Higher \\
\texttt{niqe} & Model output, one decimal & Lower \\
\texttt{musiq} & Model output, one decimal & Higher \\
\texttt{reliqs\_quality} & Resolution-agnostic quality output, six decimals & Higher \\
\texttt{laion\_aesthetic} & Model output, three decimals & Higher \\
\texttt{nima\_aesthetic} & Model output, four decimals & Higher \\
\texttt{qalign\_aesthetic} & Aesthetic-task output, four decimals & Higher \\
\texttt{fgaesq\_aesthetic} & Fine-grained aesthetic model output, six decimals & Higher \\
\texttt{clipscore} & L2-normalized image--text feature cosine similarity multiplied by 100 & Higher \\
\texttt{pac\_s} & Standard reference-free PAC-S output with $w=2.0$, six decimals & Higher \\
\bottomrule
\end{tabularx}
\end{table}

\subsection{Platform behavior}

The interaction fields are image-level views and downloads from the source metadata. They are aggregate platform events, not counts of independent respondents in the controlled annotation study. Exposure duration, recommendation mechanisms, photographer visibility, and utility for specific use cases can affect both measures, so neither is interpreted as a direct preference label.

\section{Preliminary Results}

\subsection{Annotation completion and agreement}

Each annotator receives 9,240 pair instances. Completed entries number 9,235 for annotator A, 7,916 for B, and 9,089 for C, corresponding to completion rates of 99.95\%, 85.67\%, and 98.37\%. The completed-by-all subset contains 7,830 pair instances. It is used to compute three-rater unanimity, two-to-one majority, and three-way disagreement rates in Table~\ref{tab:report2}. The reported nominal alpha uses records with at least two available valid ratings, whereas Fleiss' kappa uses complete three-rater records.

\begin{table}[htbp]
\centering
\small
\setlength{\tabcolsep}{4pt}
\renewcommand{\arraystretch}{1.15}

\renewcommand{\tabularxcolumn}[1]{m{#1}}

\caption{Pre-adjudication agreement. The three percentage columns partition the 7,830 fully completed pair instances within each dimension. These are not post-adjudication agreement statistics.}
\label{tab:report2}

\begin{tabularx}{\linewidth}{@{}
>{\hsize=1.4\hsize\raggedright\arraybackslash}X
>{\hsize=0.9\hsize\centering\arraybackslash}X
>{\hsize=0.9\hsize\centering\arraybackslash}X
>{\hsize=1.0\hsize\centering\arraybackslash}X
>{\hsize=0.9\hsize\centering\arraybackslash}X
>{\hsize=0.9\hsize\centering\arraybackslash}X@{}}

\toprule
Dimension
& Unanimous \%
& Two-to-one \%
& Three-way disagreement \%
& Fleiss kappa
& Reported nominal alpha
\\ \midrule

Clarity & 20.08 & 63.37 & 16.55 & 0.0750 & 0.0668 \\
Aesthetics & 38.21 & 54.02 & 7.77 & 0.2253 & 0.2211 \\
Image--text matching & 28.93 & 60.69 & 10.38 & 0.2147 & 0.2116 \\

\bottomrule
\end{tabularx}
\end{table}

Agreement beyond chance is low, particularly for clarity. This paper does not interpret majority aggregation as resolving the underlying uncertainty. Raters also differ in their use of ties: clarity tie rates among completed records are 24.56\%, 26.24\%, and 5.81\% for A, B, and C. For aesthetics they are 6.52\%, 14.34\%, and 0.92\%, while image--text matching has tie rates of 48.62\%, 47.84\%, and 37.53\%. These differences warrant further assessment of decision thresholds and task interpretation; they are not sufficient evidence to attribute disagreement to a single cause.

The alpha values are the existing pipeline's nominal disagreement summaries. That implementation pools within-item rating pairs when the number of available ratings varies. It should not be assumed identical to every missing-data implementation of Krippendorff's alpha. The low observed agreement remains an explicit limitation irrespective of this implementation detail.

\subsection{Comparison retention and score coverage}

The planned 27,720 pair--dimension records are partitioned as follows: 6,793 unanimous adoptions, 13,923 majority adoptions, 130 direct fourth-person decisions, 52 restored consensus decisions, 2,650 remaining three-way disagreements, 3,826 incomplete or invalid records, 258 category-invalid records from adjudication, and 88 description-invalid records. The first four groups sum to the 20,898 accepted records. The remaining 6,822 do not enter scoring for several different reasons; they are neither 6,822 distinct image pairs nor a count consisting entirely of erroneous or category-invalid annotations.

\begin{table}[htbp]
\centering
\small
\setlength{\tabcolsep}{4pt}
\renewcommand{\arraystretch}{1.15}
\caption{Scoring coverage before complete case filtering. All scored images have at least four distinct opponents in the corresponding existing outputs.}
\label{tab:report3}
\begin{tabular*}{\linewidth}{@{\extracolsep{\fill}}lrrr@{}}
\toprule
Dimension & Accepted comparisons & Scored images & Connected components \\ \midrule
Clarity & 6,602 & 1,093 & 1 \\
Aesthetics & 7,267 & 1,093 & 1 \\
Image--text matching & 7,029 & 1,089 & 1 \\
\bottomrule
\end{tabular*}
\end{table}

These counts show that targeted review restores some coverage while leaving unresolved records outside fitting. They do not establish that the scored subset is unbiased or that all retained decisions are correct.

\subsection{Associations among human dimensions and automatic metrics}

\begin{figure}[!t]
\centering\includegraphics[width=\linewidth]{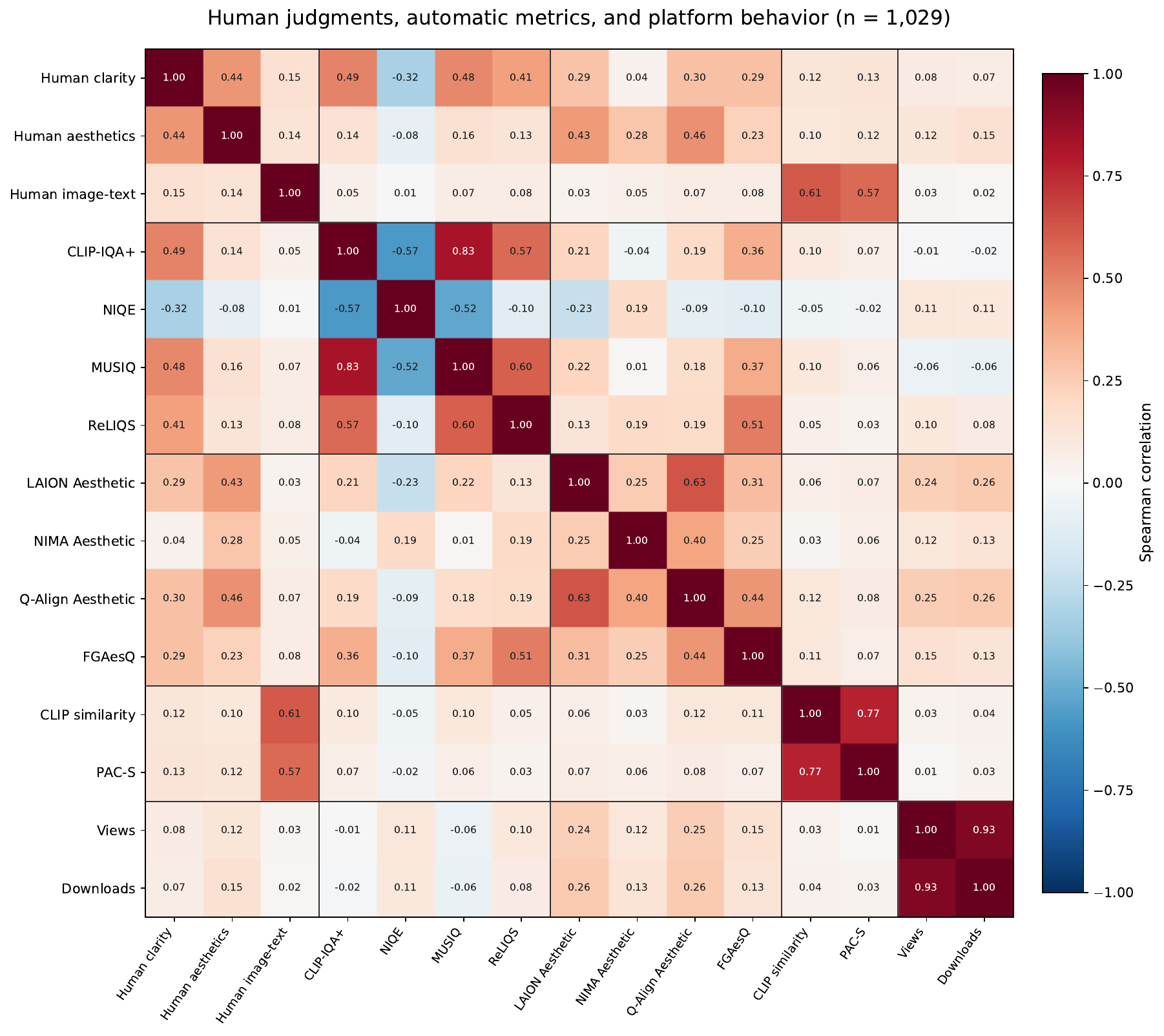}
\caption{Spearman correlations across all 15 signals on 1,029 complete cases. Automatic metrics are ordered as image quality, aesthetics, and image--text matching. NIQE retains its lower-is-better direction. Block boundaries identify the human, quality, aesthetic, image--text, and behavioral groups. Values are rounded to two decimals. This is a descriptive association analysis, not a test of causal effects or model superiority.}
\label{fig:metric-heatmap}
\end{figure}

Figure~\ref{fig:metric-heatmap} shows all signal relationships. This paper computes Spearman rank correlations on the same 1,029-image complete case subset for all ten automatic metrics. Human clarity and aesthetics correlate at 0.443, clarity and image--text matching at 0.152, and aesthetics and image--text matching at 0.140.

\begin{table}[htbp]
\centering
\small
\caption{Spearman correlations between all ten automatic metrics and the three human dimensions. NIQE is lower-is-better; negative quality associations must be interpreted accordingly.}
\label{tab:report4}

\renewcommand{\tabularxcolumn}[1]{m{#1}}

\begin{tabularx}{\linewidth}{@{}
>{\raggedright\arraybackslash}X
>{\centering\arraybackslash}X
>{\centering\arraybackslash}X
>{\centering\arraybackslash}X@{}}

\toprule
Metric & Clarity & Aesthetics & Image--text matching \\ \midrule
CLIP-IQA+ & 0.492 & 0.141 & 0.053 \\
NIQE & -0.323 & -0.080 & 0.007 \\
MUSIQ & 0.479 & 0.156 & 0.074 \\
ReLIQS & 0.413 & 0.129 & 0.077 \\
LAION Aesthetic & 0.285 & 0.429 & 0.033 \\
NIMA Aesthetic & 0.045 & 0.277 & 0.055 \\
Q-Align Aesthetic & 0.297 & 0.460 & 0.074 \\
FGAesQ & 0.294 & 0.228 & 0.076 \\
CLIP similarity & 0.123 & 0.102 & 0.614 \\
PAC-S & 0.126 & 0.123 & 0.566 \\
\bottomrule

\end{tabularx}
\end{table}

Image--text similarity measures have their strongest human association with image--text matching: CLIP similarity reaches 0.614 and PAC-S reaches 0.566. Quality measures are more closely associated with clarity: CLIP-IQA+ reaches 0.492, MUSIQ 0.479, ReLIQS 0.413, and NIQE -0.323. Among aesthetic predictors, Q-Align, LAION, NIMA, and FGAesQ correlate with human aesthetics at 0.460, 0.429, 0.277, and 0.228, respectively. These numerical rankings are descriptive and do not establish statistically significant differences between models.

Within automatic signals, CLIP-IQA+ and MUSIQ correlate at 0.826, CLIP similarity and PAC-S at 0.768, and LAION and Q-Align at 0.628. FGAesQ and ReLIQS correlate at 0.509, whereas PAC-S correlates only 0.068 with FGAesQ and 0.032 with ReLIQS. These patterns are consistent with partially overlapping measurements of technical quality, aesthetics, and semantic alignment. They do not alone establish label accuracy, construct validity, or incremental predictive value. This paper emphasizes effect sizes; no model-superiority claim is based on individual correlation p-values.

\subsection{Associations with platform behavior}

Views and downloads correlate at 0.927, whereas their associations with perceptual measures are generally weaker.

\begin{table}[htbp]
\centering
\footnotesize
\setlength{\tabcolsep}{5pt}
\caption{Spearman correlations between all human and automatic perceptual measures and platform views and downloads on 1,029 images.}
\label{tab:platform-correlations}

\renewcommand{\tabularxcolumn}[1]{m{#1}}

\begin{tabularx}{\linewidth}{@{}
>{\raggedright\arraybackslash}X
>{\centering\arraybackslash}X
>{\centering\arraybackslash}X@{}}

\toprule
Signal & Views & Downloads \\ \midrule
Human clarity & 0.080 & 0.075 \\
Human aesthetics & 0.119 & 0.155 \\
Human image--text matching & 0.026 & 0.020 \\
CLIP-IQA+ & -0.007 & -0.017 \\
NIQE & 0.113 & 0.109 \\
MUSIQ & -0.059 & -0.063 \\
ReLIQS & 0.102 & 0.082 \\
LAION Aesthetic & 0.239 & 0.265 \\
NIMA Aesthetic & 0.115 & 0.133 \\
Q-Align Aesthetic & 0.249 & 0.263 \\
FGAesQ & 0.149 & 0.132 \\
CLIP similarity & 0.033 & 0.042 \\
PAC-S & 0.015 & 0.035 \\
\bottomrule

\end{tabularx}
\end{table}

The shared exposure process, unequal visibility, and variability in platform use prevent a direct causal interpretation. These observational signals remain separate from human perceptual judgments.

\section{Additional Validation Experiments}

\subsection{Bootstrap score stability}
This paper reports 1,000 category-stratified bootstrap refits while preserving the number of comparisons contributed by each category. The median rank correlations with the released scores were 0.939 for clarity, 0.945 for aesthetics, and 0.940 for image--text matching. The median top-10\% overlap was 72.82\%, 73.79\%, and 66.02\%, respectively. These results indicate that the global ordering is stable under resampling.

The bootstrap analysis also characterizes variation at the individual-image level. The median widths of the 95\% score intervals on the 0--100 scale were 37.15 for clarity, 38.31 for aesthetics, and 23.08 for image--text matching. These intervals summarize variation under resampling of the observed comparisons.

\subsection{Split-half reliability}
Accepted category-level comparisons were repeatedly divided into two disjoint halves and refit the scoring model 200 times. The median split-half rank correlations were 0.736 for clarity, 0.757 for aesthetics, and 0.754 for image--text matching. Spearman--Brown corrected reliability estimates were 0.848, 0.861, and 0.860. The median half-versus-full rank correlations ranged from approximately 0.918 to 0.925 across dimensions.

The median top-10\% overlap between the two halves was
43.69\% for clarity, 44.66\% for aesthetics, and 28.16\%
for image--text matching. Together with the full-ranking
correlations, these results characterize the consistency
of both the overall ordering and the highest-ranked image
groups when the available comparisons are divided in half.

\subsection{Leave-one-annotator sensitivity}
The analysis fixes the 20,898 adopted comparison records and recomputed scores after excluding annotator A, B, or C. Only comparisons for which the remaining two annotators agreed were retained. Across exclusions, rank correlations with the full score ranged from 0.780--0.801 for clarity, 0.864--0.892 for aesthetics, and 0.845--0.862 for image--text matching. The retained-consensus rankings remain positively associated with the full scores. These results characterize ranking sensitivity to the retained annotator judgments within the adopted comparison set, which was determined using all annotators and adjudication.

\subsection{Scoring-model sensitivity}
The analysis compares the formal confidence-weighted Bradley--Terry model with prior weights 0.5 and 2.0, an unweighted Bradley--Terry model, and weighted or unweighted win-rate baselines. Bradley--Terry variants remained extremely close to the formal scores: rank correlations were at least 0.9971 and top-10\% overlaps were at least 91.26\% across dimensions. Win-rate baselines produced rank correlations of 0.935--0.955 with the formal scores and showed different degrees of overlap in the top-ranked image groups.

Table~\ref{tab:reliability-summary} summarizes ranking diagnostics and image-level uncertainty.

\begin{table}[htbp]
\centering
\footnotesize
\setlength{\tabcolsep}{4pt}
\caption{Human-score reliability and uncertainty on the 1,029-image analysis subset. Bootstrap and split-half rows report medians over 1,000 and 200 repetitions, respectively. Score intervals are measured in points on the 0--100 scale; the final row is a range across omitted raters.}
\label{tab:reliability-summary}
\begin{tabular*}{\linewidth}{@{\extracolsep{\fill}}lrrr@{}}
\toprule
Diagnostic & Clarity & Aesthetics & Image--text \\ \midrule
Bootstrap rank correlation & 0.939 & 0.945 & 0.940 \\
Bootstrap top-10\% overlap & 72.82\% & 73.79\% & 66.02\% \\
Median 95\% score-interval width & 37.15 & 38.31 & 23.08 \\
Split-half rank correlation & 0.736 & 0.757 & 0.754 \\
Spearman-Brown correction & 0.848 & 0.861 & 0.860 \\
Split-half top-10\% overlap & 43.69\% & 44.66\% & 28.16\% \\
Conditional leave-one-rater correlation & 0.780--0.801 & 0.864--0.892 & 0.845--0.862 \\
\bottomrule
\end{tabular*}
\end{table}

\subsection{Pairwise preference prediction}

This paper evaluates all ten automatic metrics against adopted A/B preferences on pairs whose two images belong to the final 1,029-image subset, excluding human ties. The resulting binary pools contain 5,141 clarity, 6,335 aesthetics, and 3,222 image--text matching comparisons.

For a single metric, the two image scores are computed independently and their ordering predicts the human choice; NIQE is oriented so that lower is better, and image--text metrics use each image's own original Unsplash description. No metric is retrained separately for the three human dimensions. Exact score ties are treated as abstentions and reported through coverage. To account for the slightly imbalanced proportions of A and B choices, the analysis also reports the majority-class reference and balanced accuracy.

\begin{table}[htbp]
\centering
\small
\caption{Pairwise preference accuracy in percent for all ten automatic metrics. Each metric is evaluated on all three dimensions; its accuracy denominator excludes its exact-score ties.}
\label{tab:pairwise-all}

\renewcommand{\tabularxcolumn}[1]{m{#1}}

\begin{tabularx}{\linewidth}{@{}
>{\raggedright\arraybackslash}X
>{\centering\arraybackslash}X
>{\centering\arraybackslash}X
>{\centering\arraybackslash}X@{}}

\toprule
Metric & Clarity & Aesthetics & Image--text matching \\ \midrule
CLIP-IQA+ & 69.30 & 54.18 & 52.40 \\
NIQE & 64.26 & 51.91 & 50.41 \\
MUSIQ & 67.66 & 54.77 & 53.87 \\
ReLIQS & 65.88 & 54.66 & 51.58 \\
LAION Aesthetic & 61.80 & 66.04 & 52.79 \\
NIMA Aesthetic & 51.53 & 60.57 & 51.61 \\
Q-Align Aesthetic & 62.24 & 67.56 & 53.92 \\
FGAesQ & 61.58 & 58.88 & 54.03 \\
CLIP similarity & 54.05 & 53.07 & 82.68 \\
PAC-S & 53.90 & 54.18 & 79.83 \\
\bottomrule

\end{tabularx}
\end{table}

CLIP-IQA+ achieves the highest clarity accuracy at 69.30\% (95\% interval: 68.07--70.52\%). Q-Align Aesthetic achieves the highest aesthetics accuracy at 67.56\% (66.33--68.73\%), and CLIP similarity achieves the highest image--text matching accuracy at 82.68\% (81.26--83.86\%). Accuracy intervals use 1,000 unordered-pair cluster bootstrap resamples. Tables~\ref{tab:binary-baselines} and~\ref{tab:target-performance} show the binary class composition and report interval estimates, balanced accuracy, and coverage for each metric on its intended target dimension.

\begin{table}[htbp]
\centering
\footnotesize
\setlength{\tabcolsep}{4pt}
\caption{Class composition of the full binary comparison pools. The majority-class percentage is a descriptive constant-choice reference, not a learned cross-validation result. A fair independent coin has expected accuracy 50\%; a constant prediction has balanced accuracy 50\%.}
\label{tab:binary-baselines}
\begin{tabular*}{\linewidth}{@{\extracolsep{\fill}}lrrr@{}}
\toprule
Dimension & A labels & B labels & Majority \% \\ \midrule
Clarity & 2623 & 2518 & 51.02 \\
Aesthetics & 3282 & 3053 & 51.81 \\
Image-text matching & 1636 & 1586 & 50.78 \\
\bottomrule
\end{tabular*}
\end{table}

\begin{table}[htbp]
\centering
\footnotesize
\setlength{\tabcolsep}{4pt}
\caption{Target-dimension pairwise performance in percent. C: clarity, A: aesthetics, T: image--text matching. Intervals use 1,000 unordered-pair cluster bootstrap resamples. Accuracy and balanced accuracy exclude metric abstentions; coverage is relative to the corresponding binary comparison pool.}
\label{tab:target-performance}

\renewcommand{\tabularxcolumn}[1]{m{#1}}

\begin{tabularx}{\linewidth}{@{}
>{\hsize=1.35\hsize\raggedright\arraybackslash}X
>{\hsize=0.75\hsize\centering\arraybackslash}X
>{\hsize=0.75\hsize\centering\arraybackslash}X
>{\hsize=1.45\hsize\centering\arraybackslash}X
>{\hsize=0.85\hsize\centering\arraybackslash}X
>{\hsize=0.85\hsize\centering\arraybackslash}X@{}}

\toprule
Metric & Target & Acc. & 95\% interval & Balanced & Coverage \\ \midrule
CLIP-IQA+ & C & 69.30 & 68.07--70.52 & 69.31 & 99.73 \\
NIQE & C & 64.26 & 62.92--65.57 & 64.28 & 98.02 \\
MUSIQ & C & 67.66 & 66.42--68.97 & 67.67 & 99.79 \\
ReLIQS & C & 65.88 & 64.66--67.19 & 65.88 & 100.00 \\
LAION Aesthetic & A & 66.04 & 64.90--67.29 & 66.04 & 99.97 \\
NIMA Aesthetic & A & 60.57 & 59.35--61.79 & 60.51 & 100.00 \\
Q-Align Aesthetic & A & 67.56 & 66.33--68.73 & 67.58 & 99.89 \\
FGAesQ & A & 58.88 & 57.73--60.11 & 58.88 & 100.00 \\
CLIP similarity & T & 82.68 & 81.26--83.86 & 82.68 & 99.81 \\
PAC-S & T & 79.83 & 78.51--81.23 & 79.83 & 100.00 \\
\bottomrule

\end{tabularx}
\end{table}

After the single-metric analysis, this paper fits confidence-weighted logistic combinations using five-fold cross-validation grouped by unordered image pair, with standardization fitted within each training fold. Dimension-relevant automatic combinations achieve accuracies of 70.57\%, 68.70\%, and 83.36\% for clarity, aesthetics, and image--text matching, respectively. Combinations of all ten automatic metrics achieve 71.93\%, 68.73\%, and 83.52\%; adding platform views and downloads yields 72.71\%, 69.06\%, and 83.55\%. These results summarize the predictive performance of the different feature sets. Paired uncertainty estimates could further characterize the differences between the combinations. The train-fold human Bradley--Terry reference achieves 83.76\%, 82.35\%, and 92.92\%, respectively, and serves as an internal reference based on human judgments.

The evaluation measures agreement with adopted human choices on held-out image pairs. Because an image may appear in both training and test pairs with different opponents, these results characterize prediction of unseen comparisons among the available images. Image-disjoint evaluation can further assess performance on previously unseen photographs.

\subsection{Interpretation of the combined evidence}

The experiments provide complementary evidence about the dataset and its evaluation signals. Correlation and pairwise accuracy characterize the alignment between automatic metrics and each human dimension. Bootstrap and split-half analyses describe the stability of the overall ranking, individual-image scores, and top-ranked groups under the specified resampling schemes. The conditional leave-one-rater analysis examines ranking sensitivity within the adopted comparison set, which was determined using all raters and adjudication. Platform interactions provide an observational perspective alongside human judgments and automatic scores. Reporting these signals separately preserves their distinct interpretations and supports further analysis of their relationships.

\section{Limitations and Responsible Use}

The dataset is drawn from one photography platform using category-based sampling. Its findings therefore describe the selected source pool and analysis subset. Categories overlap because images can have multiple labels, and subgroup estimates depend on the available images and comparisons.

Three annotators provide the original judgments. Fleiss' kappa is 0.075 for clarity, 0.225 for aesthetics, and 0.215 for image--text matching. The comparisons connecting the images are limited in number, and the scores depend on confidence weights, tie handling, and regularization. Section~6 examines how rankings vary under resampling and alternative scoring choices.

\section{Data Access and Reproducibility}

\subsection{Release boundary and licensing}

The Unsplash Full Dataset was accessed for non-commercial academic research and downloaded on December 27, 2025. This report does not redistribute the source photographs, original descriptions, or interaction records. The arXiv source package contains the manuscript and aggregate figures; it does not include image identifiers linked to annotations or scores. 

\subsection{Reproducibility materials}

The paper describes the category vocabulary, annotation protocol, aggregation, scoring, and evaluation procedures. The accompanying source package does not include a separate code or annotation package. Reproducing image-level analyses requires access to the source dataset under its applicable terms.

\subsection{Evaluation split status}

The pairwise prediction experiments reported here group comparisons by image pair. A photograph can therefore appear in both training and test folds with different opponents. A separate image-disjoint split has been prepared for subsequent model-training experiments and is not used for the prediction results reported in this paper.

\section{Ethics, Privacy, and Annotation Governance}

The source collection can contain people, places, usernames, descriptions, and interaction metadata. This resource is not intended for identity recognition, demographic inference, surveillance, ranking photographers, or high-stakes decisions about photographers or depicted individuals. The figures use schematic illustrations and aggregate statistics rather than source photographs.

The annotators were paid above 100 RMB per hour and informed that the data would be used for research publication and public release. They used PCs or laptops that met the task's minimum requirements. The arXiv source package contains no annotator identities or demographic attributes; rater identifiers are used in the analysis of completion, agreement, and aggregation.

\section{Conclusion}

This paper presents a real-photograph evaluation resource linking human judgments, platform behavior, and ten automatic metrics at the image level. The workflow covers category discovery, sampling, pairwise annotation, targeted adjudication, and global score estimation. Bootstrap, split-half, leave-one-annotator, and scoring-model analyses characterize ranking stability and sensitivity under the evaluated settings.

Automatic metrics show dimension-specific associations with human judgments, while platform interactions provide an observational signal that is generally weakly associated with the perceptual scores. Together, these results support studying human judgments, automatic assessment, and platform behavior as complementary signals. Future work can extend image-disjoint predictive evaluation and category-specific analysis.

\appendix
\section{Data Fields}

The current complete case table has 23 fields. The image field identifies a photograph; categories stores its content memberships. clarity\_score, aesthetics\_score, and text\_image\_match\_score are transformed Bradley--Terry scores. The corresponding three opponents fields count distinct opponents, and the three score\_status fields describe score availability. stats\_views and stats\_downloads retain source interaction counts. clipiqa\_plus, niqe, musiq, reliqs\_quality, laion\_aesthetic, nima\_aesthetic, qalign\_aesthetic, fgaesq\_aesthetic, clipscore, and pac\_s store the ten computed automatic measures. All fields describe image-level records; category counts need not sum to the number of distinct images.

\section{Category Vocabulary}

The 19 categories are people and portraits; pets; wildlife; flowers and plants; natural landscapes; cities and architecture; historical sites and religious culture; home interiors; food and beverages; clothing and accessories; automotive and transportation; outdoor sports; culture and arts; performances and events; business and finance; commercial and retail; technology and equipment; industrial facilities; and everyday life. These are English renderings of the working Chinese labels; multiple memberships are allowed.
\end{document}